\documentclass[10pt,twocolumn,letterpaper]{article}

\usepackage[pagenumbers]{cvpr} 

\usepackage{colortbl}

\usepackage{tcolorbox}
\tcbuselibrary{breakable}

\newtcolorbox{promptbox}[1][]{
  colback=gray!6,
  colframe=black!70,
  coltitle=white,
  colbacktitle=black!75,
  fonttitle=\bfseries\small,
  fontupper=\small,
  title=#1,
  boxrule=0.6pt,
  arc=2pt,
  left=6pt, right=6pt, top=5pt, bottom=5pt,
  breakable
}

\definecolor{cvprblue}{rgb}{0.21,0.49,0.74}
\usepackage[pagebackref,breaklinks,colorlinks,allcolors=cvprblue]{hyperref}

\def\confName{CVPR}
\def\confYear{2027}

\title{View-to-Reason: Endowing Unified Multimodal Models with 3D Geometric Awareness}

\author{
\textbf{Srinjay Sarkar}$^{1}$
\textbf{Ozgur Kara}$^{1}$ 
\textbf{Samyak Jha}$^{2}$ 
\textbf{Bikram Boote}$^{1}$
\textbf{Junho Kim}$^{1\dagger}$
\textbf{James M. Rehg}$^{1\dagger}$ \\[6pt]
$^{1}$University of Illinois Urbana-Champaign \qquad
$^{2}$Indian Institute of Technology Dhanbad
}

\begin{document}
\let\oldaddcontentsline\addcontentsline
\def\addcontentsline#1#2#3{}
\maketitle
\renewcommand{\thefootnote}{\fnsymbol{footnote}}%
  \footnotetext[2]{Joint Corresponding authors.}%
\begin{abstract}
Multimodal Large Language Models (MLLMs) achieve strong results on 2D multimodal benchmarks, yet they remain weak at 3D spatial reasoning. A key reason lies in how they are trained: they operate on individual 2D views, with no constraint enforcing 3D consistency across the scene. We introduce View-to-Reason (V2R), a two-stage distillation framework that first teaches a multimodal model 3D geometry and then transfers this knowledge to a model that reasons from images alone. In the first stage, we train the model on novel view synthesis: given a few posed views of a scene, the model must generate how the scene appears from a new camera viewpoint. This geometric signal learned during novel view synthesis directly shapes the representations the model uses for reasoning. In the second stage, to remove the need for camera poses at inference, we develop Look-Around Distillation, which transfers the spatial knowledge of this teacher to the student. During distillation, the teacher also generates in-between views that let the student ``look around'' the scene. Our comprehensive evaluation across diverse spatial reasoning and 3D scene understanding benchmarks demonstrates consistent improvements over existing baselines.

\end{abstract}    
\begin{figure}[!t]
    \centering
    \includegraphics[width=0.99\columnwidth]{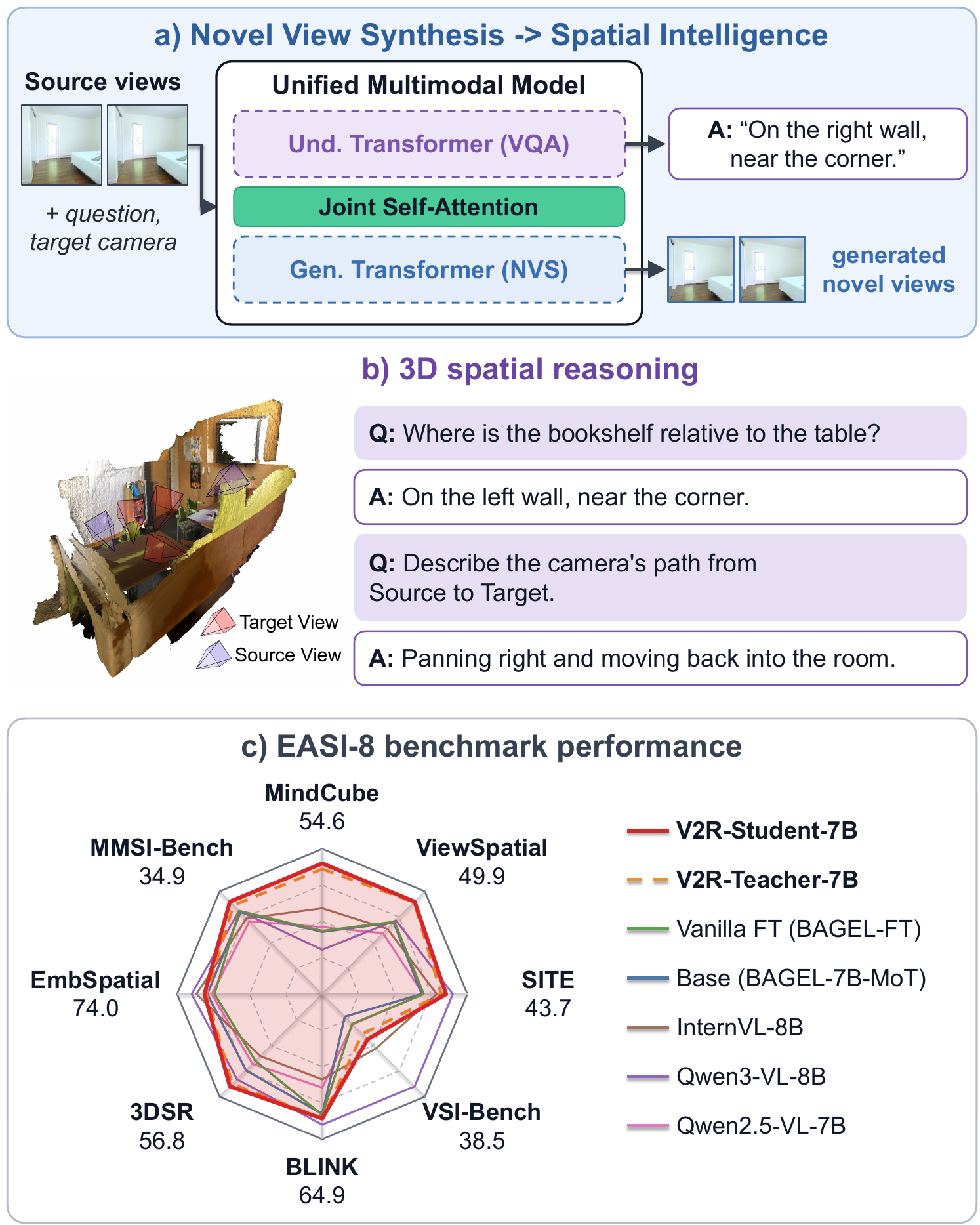}
    \vspace{-3mm}
    \caption{\textbf{Geometric Knowledge Transfer via Novel View Synthesis.} We show that training a unified multimodal model on novel view synthesis (NVS) injects robust 3D spatial priors (Top). We then distill this teacher into a student model, enabling accurate spatial reasoning and scene understanding without requiring camera poses or external 3D encoders at inference time (Bottom).}
    \vspace{-2mm}
    \label{fig:teaser}
\end{figure}

\section{Introduction}
\label{sec:intro}
Despite remarkable progress in Multimodal Large Language Models (MLLMs), extending their capabilities beyond visual perception to support embodied agents, spatially aware assistants, and interactive AI systems requires a deeper understanding of 3D scenes~\cite{hong20233d, du2024embspatial}. Such capabilities demand reasoning not only about what is visible in an image, but also about how objects are arranged in space, their relative distances and orientations, and how their appearances change across viewpoints~\cite{chen2024spatialvlm,cheng2024spatialrgpt}. 

Yet current MLLMs remain brittle in 3D spatial reasoning~\cite{cai2025holisticevaluationmultimodalllms, yang2025thinking}. This limitation is partly because standard vision-language objectives supervise models only to describe what is visible within individual 2D frames, never requiring them to construct a geometrically consistent 3D representation of the underlying scene~\cite{el2024probing, tong2024cambrian1fullyopenvisioncentric, wang2025ross3d}. To inject 3D geometric awareness into MLLMs, recent works have largely followed two paradigms. The first augments 2D MLLMs with explicit 3D scene representations, such as point clouds, voxel grids, or bird's-eye-view (BEV) maps~\cite{zhu2025llava3dsimpleeffectivepathway,qi2026gpt4scene}, or extracts implicit geometric priors from external feed-forward 3D reconstruction backbones~\cite{zheng2025learning,wu2025spatialmllmboostingmllmcapabilities,fan2026vlm3r}. However, these methods typically require ground-truth 3D sensor data or auxiliary 3D encoders at inference time, which increases computational overhead and limits practical deployment. The second leverages the synergy between multimodal understanding and generation within Unified Multimodal Models (UMMs) such as BAGEL~\cite{deng2025bagel}. Notably, \textit{Omni-View}~\cite{hu2025omniview} demonstrates that jointly learning multi-view generation and depth-pose estimation can facilitate 3D scene understanding within a unified model. Nevertheless, this line of work focuses on joint geometry and generation, leaving open how to transfer geometric knowledge to 3D spatial reasoning without camera poses or generation pathways at inference time.

In this work, we delve into a central question \textit{``Can novel view synthesis improve 3D spatial reasoning in UMMs and can the acquired geometric knowledge be transferred to models that operate without camera poses at inference time?''} We explore novel view synthesis (NVS) as a scalable pretext task, where predicting how a scene would appear under different viewpoints encourages models to learn the underlying 3D structure, spatial relationships, and cross-view correspondence. By coupling the understanding and generation pathways in a UMM, NVS training can encourage the understanding pathway to learn geometry aware representations that can support 3D spatial reasoning.

However, translating such NVS-based geometric learning into 3D spatial reasoning still presents a practical challenge. While NVS training and inference rely on explicit camera geometry (\textit{e.g.,} Pl\"ucker ray embeddings), these models must often reason directly from 2D visual observations without access to camera poses during inference. Although camera-ray dropout can reduce reliance on explicit geometric inputs, removing such conditioning can still degrade spatial reasoning performance. Moreover, retaining the full generation pathway at inference introduces additional overhead that is unnecessary for spatial reasoning.

To bridge this gap, we propose \textit{View-to-Reason (V2R)}, a two-stage framework that couples NVS-based geometric learning with knowledge distillation to enhance 3D spatial reasoning in UMMs. We first establish a geometry-aware teacher policy by jointly training a UMM on spatial VQA and NVS. By conditioning novel-view generation on both visual understanding features and generation latents alongside camera-ray embeddings, NVS supervision encourages the shared representations to capture implicit cross-view correspondences and 3D scene geometry, while camera-ray dropout reduces reliance on explicit camera information. We then transfer the acquired geometric knowledge to a student policy initialized from the understanding pathway alone. Through \textit{Look-Around Distillation}, the teacher synthesizes intermediate novel views to enrich the student's visual context, while its pose-conditioned predictions provide answer-level supervision through knowledge distillation. Combined with supervised cross-entropy on VQA samples, this enables the student to perform 3D spatial reasoning without requiring camera poses or a generation pathway at inference.

Extensive experiments across diverse 3D spatial reasoning and scene understanding benchmarks demonstrate that \textit{V2R} consistently outperforms existing 2D MLLMS, and UMM baselines without requiring camera poses or external 3D encoders at inference. Beyond achieving strong spatial reasoning, \textit{V2R} preserves high-fidelity novel view synthesis capabilities, validating the mutual relationship between generative 3D geometric learning and spatial reasoning.

Our main contributions are summarized as follows:
\begin{itemize}
    \item We demonstrate that novel view synthesis with image conditioning from the understanding branch and camera-ray dropout is a powerful pretext task for injecting 3D spatial knowledge into a unified multimodal model.
    
    \item We introduce a distillation recipe that transfers geometric knowledge from NVS-trained teacher to a multimodal student that requires neither camera poses nor a generation pathway at inference time.
    
    \item  We propose \textit{Look-Around Distillation}, leveraging the teacher's generative pathway to synthesize auxiliary novel views which provide expanded visual context to the student during distillation.
\end{itemize}
\section{Related Work}
\label{sec:related}

\paragraph{3D Scene Understanding and Novel View Synthesis.}
MLLMs for 3D question answering~\cite{azuma2022scanqa,ma2022sqa3d},
grounding~\cite{chen2020scanrefer,achlioptas2020referit3d}, and spatial
reasoning~\cite{chen2024spatialvlm,cheng2024spatialrgpt,yang2025thinking} add 3D
structure explicitly, through point clouds~\cite{hong20233d,huang2023embodied}, voxel or
BEV maps~\cite{zhu2024llava,qi2026gpt4scene}, 3D position
embeddings~\cite{zheng2025video}, or reconstructive tuning~\cite{wang2025ross3d}, or
implicitly, through features from reconstruction
models~\cite{wang2024dust3r,wang2025vggt,wang2025continuous}, as in
VG-LLM~\cite{zheng2026learning} and
VLM-3R~\cite{fan2026vlm3r}. These methods need 3D inputs, camera poses, or an extra 3D
encoder at test time. 3D-aware representation learning avoids this, but relies on
reconstructing observed content or matching external 3D
features~\cite{weinzaepfel2022croco,yue2024improving,wang2025reconstructive,huang20263drs}.
Novel view synthesis has progressed from per-scene
optimization~\cite{mildenhall2021nerf,kerbl20233d} to feed-forward~\cite{yu2021pixelnerf,jin2024lvsm}
and camera-conditioned generative
models~\cite{liu2023zero,sargent2024zeronvs,gao2024cat3d,wang2024motionctrl,he2024cameractrl,zhou2025stable}
based on Pl\"ucker rays, yet it is studied as an end goal. We
connect the two lines of work: NVS serves as a pretext task, and its geometry is moved
into a standard 2D backbone that needs neither poses nor a 3D encoder.

\begin{figure*}[t!]
\centering
\includegraphics[width=\linewidth]{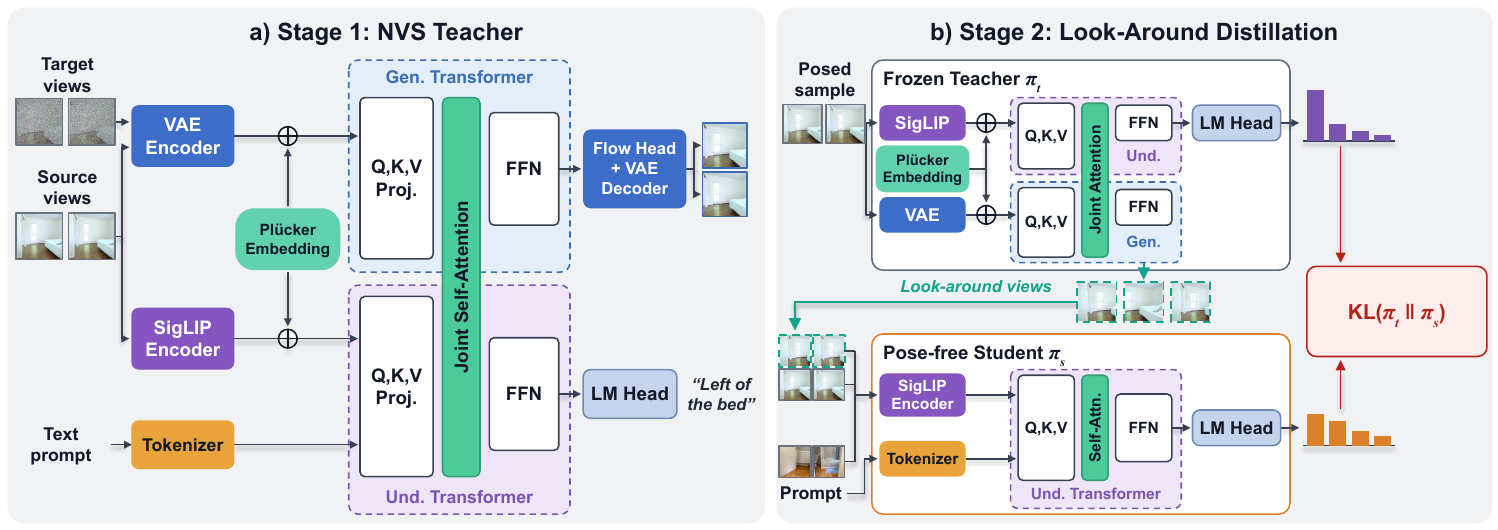}
\vspace{-7mm}
\caption{\textbf{Framework Overview.} In \textbf{Stage 1}, we train a geometry-aware teacher $\pi_t$ via flow-matching NVS with dual-pathway source conditioning. In \textbf{Stage 2}, Look-Around Distillation transfers this 3D spatial knowledge to a  student $\pi_s$ using teacher-synthesized look-around views.}

\label{fig:method_overview}
\end{figure*}

\paragraph{Unified Multimodal Models.}
Unified multimodal models (UMMs) combine understanding and generation in one network,
using discrete visual tokens~\cite{team2024chameleon,wang2024emu3}, hybrid
autoregressive diffusion objectives~\cite{zhou2025transfusion,xie2025show}, decoupled
encoders~\cite{wu2025janus,chen2025janus}, or LLM-conditioned diffusion
decoders~\cite{pan2025transfer,chen2025blip3}. BAGEL~\cite{deng2025bagel} couples
understanding and generation experts through shared self-attention in a
Mixture-of-Transformers~\cite{liang2024mixture} architecture. Recent work uses generation to aid
reasoning by sketching visual thoughts~\cite{li2025imaginereasoningspacemultimodal}, imagining new views with a world model~\cite{yang2026mindjourney,lu2025genex}, or jointly learning multi-view generation and geometry~\cite{hu2025omniview}. However, these methods either treat generation as a separate skill or keep the generator at inference, which adds cost. We use novel view synthesis only as a training signal and distill its benefit into a model without a generation pathway.

\paragraph{Knowledge Distillation.} Knowledge distillation transfers capabilities from a teacher network to a student by supervising the student with the teacher's output distributions~\cite{hinton2015distilling,kim2016sequence}, including in self-distillation setups where both models share the same architecture~\cite{furlanello2018born,zhang2019your}. While widely adopted for sequence-level compression and knowledge transfer in language and vision-language models~\cite{bengio2015scheduled,agarwal2024policy,gu2024minillm}, standard distillation assumes the teacher and student observe identical inputs. In contrast, distillation with privileged information~\cite{chen2020learning,lopez2015unifying} allows a teacher to exploit richer conditioning signals during training that are absent at deployment. We combine these ideas: a geometry-aware UMM teacher trained with camera poses and NVS supervision transfers its 3D spatial reasoning knowledge to a student, using teacher-synthesized look-around views to bridge the visual gap.

\section{Method}
\label{sec:method}

\paragraph{Task Formulation.}
Given a set of $N$ 2D RGB frames $\mathcal{I} = \{I^{(i)}\}_{i=1}^N$ depicting an arbitrary 3D scene and an associated language query $x$, our goal is to learn a multimodal policy that outputs an accurate spatial response $y$. Unlike standard 3D spatial reasoning models that rely on multi-view camera poses or external inputs in the form of point clouds or depth maps, our inference pipeline operates strictly on RGB inputs and requires no camera intrinsics, extrinsics, or depth measurements at test time.

\paragraph{Architecture Overview.}

Existing vision-language understanding objectives supervise MLLMs to recognize and understand content across 2D images, never requiring the model to construct a consistent 3D representation of the underlying scene. Conversely, generative novel view synthesis (NVS) explicitly requires 3D geometric reasoning by the model, but relies on ground-truth camera intrinsics and extrinsics that are unavailable for standard spatial reasoning tasks at test time. In order to bridge this gap, as illustrated in~\cref{fig:method_overview}, we propose \emph{View-to-Reason} (V2R): a two-stage teacher student framework built upon the UMM architecture.
Specifically, in \textit{Stage 1}, we construct a geometry-grounded teacher by jointly co-training on spatial VQA and flow matching novel view synthesis as illustrated in ~\cref{fig:method_overview}(a), routing the source views through both the understanding and generation pathways to compel the shared backbone to internalize 3D scene geometry. In \textit{Stage 2}, we distill this learned 3D scene geometry into a student model via \textit{Look-Around Distillation} by using teacher synthesized \textit{look-around} views, enabling the student to achieve robust spatial reasoning at test time without requiring any camera poses or other external inputs.

\paragraph{Training and Supervision.}
During training, our framework leverages two datasets paired with three supervision signals across Stage~1 and Stage~2. First, we use a spatial VQA dataset $\mathcal{D}_{\text{VQA}} = \{(\mathcal{I}, x, y^*)\}$, where $\mathcal{I}$ denotes single-view or multi-view RGB images, $x$ is a spatial reasoning question, and $y^*$ is the ground-truth textual answer. Second, we use a posed multi-view dataset $\mathcal{D}_{\text{NVS}} = \{(\mathcal{I}, \mathcal{C})\}$ sampled from continuous video trajectories of 3D scenes, where each sequence of RGB frames $\mathcal{I}$ is paired with calibrated camera poses $\mathcal{C}$ (intrinsics and extrinsics). For Stage~2, we derive a distillation set
$\mathcal{D}_{\text{distill}} = \{(\mathcal{I}_{\text{src}}, \mathcal{R}_{\text{src}}, x)\}$
from $\mathcal{D}_{\text{NVS}}$: for each posed sequence, we sample $N$ source views along  with their poses
($\mathcal{I}_{\text{src}}$, $\mathcal{C}_{\text{src}}$) and pair them with a spatial reasoning query $x$. In \textit{Stage~1}, the teacher is jointly supervised by two loss signals: an autoregressive language modeling loss on $\mathcal{D}_{\text{VQA}}$ that trains the understanding branch to predict accurate textual responses via next-token cross-entropy, and a continuous flow-matching novel view synthesis loss on $\mathcal{D}_{\text{NVS}}$ that trains the generation branch to synthesize novel viewpoints conditioned on posed views and camera rays. 
In \textit{Stage~2}, we optimize the student with a distillation loss on $\mathcal{D}_{\text{distill}}$ alongside a language modeling loss on uncalibrated VQA samples.

\subsection{Learning 3D Geometry through NVS}
\label{subsec:stage1}

\paragraph{Flow-Matching Novel View Synthesis.}
The primary goal of Stage~1 is to train a geometry-aware teacher policy $\pi_t$ by injecting explicit 3D scene geometry into the UMM backbone alongside spatial VQA. To achieve this, we formulate NVS as a rectified flow-matching task on posed multi-view sequences $(\mathcal{I}, \mathcal{C}) \sim \mathcal{D}_{\text{NVS}}$. At each training step, we partition a sequence into $N$ calibrated source views $\mathcal{I}_{\text{src}} = \{I_{\text{src}}^{(i)}\}_{i=1}^{N}$ with camera parameters $\mathcal{C}_{\text{src}} = \{C_{\text{src}}^{(i)}\}_{i=1}^{N}$, and $M$ target views $\mathcal{I}_{\text{tgt}} = \{I_{\text{tgt}}^{(j)}\}_{j=1}^{M}$ with target camera parameters $\mathcal{C}_{\text{tgt}} = \{C_{\text{tgt}}^{(j)}\}_{j=1}^{M}$. To provide a continuous, pixel-aligned 3D coordinate frame across different viewpoints, we parameterize each camera pose $C$ as dense 6D Pl\"ucker ray coordinates $\mathcal{R} \in \mathbb{R}^{H \times W \times 6}$, where each pixel ray $\mathbf{r} = (\mathbf{d}, \mathbf{o} \times \mathbf{d})$ encodes the normalized ray direction $\mathbf{d} \in \mathbb{R}^3$ and the moment vector $\mathbf{o} \times \mathbf{d} \in \mathbb{R}^3$ from camera origin $\mathbf{o}$.

To train the generation branch to synthesize target viewpoints $\mathcal{I}_{\text{tgt}}$ from the posed source views, each ground-truth target image $I_{\text{tgt}}^{(j)}$ is encoded by the generation branch into clean latent tokens $z_1 = E_{\text{vae}}(I_{\text{tgt}}^{(j)})$. Following rectified flow matching~\cite{lipman2022flow}, we sample standard Gaussian noise $z_0 \sim \mathcal{N}(0, \mathbf{I})$ and construct a linear interpolation along timestep $t \in [0, 1]$ with target velocity field $v_t^*$:
\begin{equation}
z_t = (1 - t)z_0 + tz_1, \quad v_t^* = z_1 - z_0.
\end{equation}
The noisy target latents $z_t$ are added element-wise with target camera-ray embeddings and processed through the transformer, where shared multimodal self-attention layers allow target tokens to attend to the encoded source views $\mathcal{S}_{\text{src}}$ and text tokens $e_{\text{text}}$. A flow-matching prediction head $v_\psi$ then regresses the target velocity field via the mean-squared error:
\begin{equation}
\label{eq:nvs_loss}
\mathcal{L}_{\text{NVS}} = \mathbb{E}_{t, z_0, z_1} \left[ \left\| v_\psi(z_t, t; \mathcal{S}_{\text{src}}, \mathcal{R}_{\text{tgt}}, e_{\text{text}}) - v_t^* \right\|_2^2 \right].
\end{equation}
Optimizing $\mathcal{L}_{\text{NVS}}$ forces the shared multi-modal self-attention layers to triangulate 3D ray intersections across source views, resolve depth and occlusions, and project scene structures into the target views, thereby compelling the backbone to build a view-consistent 3D representation rather than relying on 2D appearance.

\paragraph{Dual-pathway Source Conditioning.}
A critical design question in unified architectures is how source views $\mathcal{I}_{\text{src}}$ should be routed during the flow matching NVS training. If source views are encoded solely through the generation branch ($E_{\text{gen}}$), gradients from $\mathcal{L}_{\text{NVS}}$ bypass the visual understanding encoder ($E_{\text{und}}$) and its projector ($P_{\text{und}}$) entirely, influencing the understanding pathway only indirectly through shared transformer self-attention. To directly compel the understanding branch to extract 3D geometric correspondences, our teacher routes each source view $I_{\text{src}}^{(i)}$ through both the understanding and generation branches as depicted in~\cref{fig:method_overview}:
\begin{equation}
e_{\text{und}}^{(i)} = P_{\text{und}}\big(E_{\text{und}}(I_{\text{src}}^{(i)})\big), \quad e_{\text{gen}}^{(i)} = P_{\text{gen}}\big(E_{\text{gen}}(I_{\text{src}}^{(i)})\big).
\end{equation}
To inject explicit 3D camera geometry into both pathways, lightweight ray embedders $\phi_{\text{ray}}^{\text{und}}$ and $\phi_{\text{ray}}^{\text{gen}}$ project the source Pl\"ucker ray coordinates $\mathcal{R}_{\text{src}}^{(i)}$ into the respective token spaces, which are added element-wise to both source representations:
\begin{equation}
\tilde{e}_{\text{und}}^{(i)} = e_{\text{und}}^{(i)} + m_{\text{ray}}\phi_{\text{ray}}^{\text{und}}(\mathcal{R}_{\text{src}}^{(i)}), \quad \tilde{e}_{\text{gen}}^{(i)} = e_{\text{gen}}^{(i)} + m_{\text{ray}}\phi_{\text{ray}}^{\text{gen}}(\mathcal{R}_{\text{src}}^{(i)}),
\end{equation}
where $m_{\text{ray}} \in \{0, 1\}$ is a binary mask governed by our source ray dropout strategy, and $\mathcal{S}_{\text{src}} = \{\tilde{e}_{\text{und}}^{(i)}, \tilde{e}_{\text{gen}}^{(i)}\}_{i=1}^{N}$ forms the complete multi-view source context.

\subsection{Look-Around Distillation}
\label{subsec:stage2}

Although camera-ray dropout allows the geometry aware teacher $\pi_t$ to process images at test time without camera poses, removing them during inference still underutilizes the teacher's stronger pose-conditioned reasoning capacity. To overcome this limitation, \textit{Stage 2} transfers the teacher's pose-privileged geometric knowledge into a student policy $\pi_s$. This student model accepts 2D images $\mathcal{I}$ without any camera pose  and a text query $x$, acting as a replacement for the base UMM.

\paragraph{Look-Around View Synthesis.}
Directly distilling the  teacher into the student on sparse source views $\mathcal{I}_{\text{src}}$ creates a visual bottleneck when source views are separated by wide distances, the geometry aware teacher can resolve the 3D layout using explicit Pl\"ucker rays $\mathcal{R}_{\text{src}}$, whereas the  student lacks sufficient visual overlap to establish cross-view correspondences on its own. To bridge this gap, we leverage \textit{Stage 1} teacher's generation pathway ($G_t$) to synthesize $K$ auxiliary intermediate views before distillation. Given a posed training sample $(\mathcal{I}_{\text{src}}, \mathcal{R}_{\text{src}}, x) \sim \mathcal{D}_{\text{NVS}}$, we interpolate $K$ intermediate camera trajectories $\mathcal{R}_{\text{tgt}}$ between the source viewpoints and generate look-around novel views:
\begin{equation}
\hat{\mathcal{I}}_{\text{novel}} = \{\hat{I}_{\text{tgt}}^{(m)}\}_{m=1}^{K} = G_t(\mathcal{I}_{\text{src}}, \mathcal{R}_{\text{src}}, \mathcal{R}_{\text{tgt}}).
\end{equation}
These teacher-synthesized intermediate views provide dense visual context to the student without requiring ground-truth intermediate frames.

\paragraph{Geometric Knowledge Transfer.} Using the synthesized look-around views, we formulate a distillation objective that aligns the student $\pi_s$ with the teacher $\pi_t$. Specifically, we feed the expanded view set $\mathcal{I}_{\text{src}} \cup \hat{\mathcal{I}}_{\text{novel}}$ to the student $\pi_s$, while feeding the frozen teacher $\pi_t$ only the posed source views $(\mathcal{I}_{\text{src}}, \mathcal{R}_{\text{src}})$:
\begin{equation}
\label{eq:lasd}
\begin{aligned}
\mathcal{L}_{\text{LASD}} = \mathbb{E}_{\mathcal{D}_{\text{NVS}}} \Big[ D_{\text{KL}} \big( &\pi_t(\cdot \mid \mathcal{I}_{\text{src}}, \mathcal{R}_{\text{src}}, x) \\
&\parallel \pi_s(\cdot \mid \mathcal{I}_{\text{src}} \cup \hat{\mathcal{I}}_{\text{novel}}, x) \big) \Big].
\end{aligned}
\end{equation}
Exposing the student to $\hat{\mathcal{I}}_{\text{novel}}$ during training allows its understanding self-attention layers to link cross-view visual correspondences, compelling $\pi_s$ to internalize the teacher's 3D-grounded spatial knowledge without needing camera poses or view synthesis at test time.

\subsection{Two-stage Training and Objectives}

\paragraph{Stage 1: Teacher Training.} In Stage~1, we jointly train the geometry-aware teacher $\pi_t$ on $\mathcal{D}_{\text{VQA}}$ and $\mathcal{D}_{\text{NVS}}$. On $\mathcal{D}_{\text{VQA}}$, we supervise the understanding branch via standard autoregressive cross-entropy loss over the ground-truth response tokens $y^*$:
\begin{equation}
\label{eq:vqa_loss}
\mathcal{L}_{\text{VQA}} = \mathbb{E}_{(\mathcal{I}, x, y^*) \sim \mathcal{D}_{\text{VQA}}} \Big[ - \sum\nolimits_{k=1}^{T} \log \pi_t(y^*_k \mid \mathcal{I}, x, y^*_{<k}) \Big].
\end{equation}
Simultaneously, on  $\mathcal{D}_{\text{NVS}}$, we optimize the flow-matching novel view synthesis loss $\mathcal{L}_{\text{NVS}}$ (\cref{eq:nvs_loss}) using dual-pathway source conditioning. To prevent the teacher from becoming overly reliant on explicit camera poses and ensure it can also process images without camera poses, we apply stochastic source camera-ray dropout ($m_{\text{ray}} = 0$ with probability $p_{\text{drop}}$) during training. The overall Stage~1 training objective is formulated as:
\begin{equation}
\mathcal{L}_{\text{Stage1}} = \lambda_{\text{VQA}} \mathcal{L}_{\text{VQA}} + \lambda_{\text{NVS}} \mathcal{L}_{\text{NVS}},
\end{equation}
where $\lambda_{\text{VQA}}$ and $\lambda_{\text{NVS}}$ balance language-level spatial reasoning and 3D generative supervision respectively.

\paragraph{Stage 2: Student Distillation.}
In Stage~2, we freeze the Stage~1 teacher $\pi_t$ and train the student policy $\pi_s$ by jointly optimizing over the posed multi-view dataset $\mathcal{D}_{\text{NVS}}$ and the spatial VQA dataset $\mathcal{D}_{\text{VQA}}$. On $\mathcal{D}_{\text{NVS}}$, we construct spatial reasoning queries and answers over the posed trajectories, use the teacher's generation branch to synthesize $K$ intermediate look-around views $\hat{\mathcal{I}}_{\text{novel}}$, and optimize the \textit{Look-Around Distillation} objective $\mathcal{L}_{\text{LASD}}$ (\cref{eq:lasd}). Because $\mathcal{D}_{\text{NVS}}$ consists solely of continuous video trajectories augmented with synthetic views, optimizing $\mathcal{L}_{\text{LASD}}$ in isolation risks overfitting the student to dense view interpolations and a narrow scene distribution. We therefore simultaneously supervise $\pi_s$ on $\mathcal{D}_{\text{VQA}}$ using the standard autoregressive cross-entropy loss $\mathcal{L}_{\text{VQA}}$ (~\cref{eq:vqa_loss}) evaluated on the student policy. The overall training objective is formulated as:
{\setlength{\abovedisplayskip}{4pt}\setlength{\belowdisplayskip}{4pt}
\begin{equation}
\mathcal{L}_{\text{Stage2}} = \lambda_{\text{VQA}} \mathcal{L}_{\text{VQA}} + \lambda_{\text{LASD}} \mathcal{L}_{\text{LASD}},
\end{equation}}%
where $\lambda_{\text{VQA}}$ and $\lambda_{\text{LASD}}$ balance ground-truth language supervision and privileged teacher alignment.
\section{Experiments}
\label{sec:experiments}

\subsection{Experimental Setting}
\label{subsec:exp_setting}

\paragraph{Implementation and Datasets.}
We conduct our spatial VQA and distillation experiments using the SenseNova-SI-800K dataset~\cite{cai2025holisticevaluationmultimodalllms}, a large-scale curation of multi-view and single-view spatial intelligence samples spanning diverse 3D environments and spatial reasoning taxonomies (\textit{e.g.,} relative distance, perspective taking, cross-view correspondence, and object localization). For computationally efficient training and controlled comparisons across all model variants, we sample a representative 100K subset, denoted as SSI-100K. To supervise NVS in Stage 1, we pair SSI-100K with posed multi-view trajectories from RealEstate10K (Re10K)~\cite{zhou2018stereo}, using a 20K-scene subset from its training split with calibrated camera parameters.

We initialize both our teacher and student models from the pretrained UMM backbone, BAGEL-7B-MoT~\cite{deng2025bagel}. In Stage 1, the teacher is trained jointly on spatial VQA samples from SSI-100K and posed multi-view trajectories from Re10K. For each training step, we stochastically sample $N = 3$ or $4$ source views and generate $M = 4$ target views. We parameterize the camera rays using 6D Pl\"ucker coordinates relative to the first source frame, and apply source camera-ray dropout with probability $p_{\text{drop}} = 0.5$. In Stage 2 we perform \textit{Look-Around Distillation} from the teacher to the student on a 100K composite mixture ($40\text{K}$ posed Re10K distillation samples in $\mathcal{D}_{\text{distill}}$ paired with a subset of $60\text{K}$ VQA samples in $\mathcal{D}_{\text{VQA}}$). Specifically \textit{Look-Around Distillation} uses the 40K posed samples from $\mathcal{D}_{\text{distill}}$, where the teacher operates with ground truth camera rays synthesizes $K = 4$ intermediate novel views along interpolated camera trajectories, augmenting the student's visual input.

\begin{table*}[!t]
\centering
\caption{\textbf{Comparison results on the EASI-8 spatial intelligence benchmark}. Best and second-best results are in \textbf{bold} and \underline{underlined}.}
\vspace{-3mm}
\label{tab:easi8_main}
\footnotesize
\setlength{\tabcolsep}{5pt}
\resizebox{0.85\textwidth}{!}{%
\begin{tabular}{l | c c c c c c c c | c}
\toprule
\textbf{Method} & \textbf{VSI-Bench} & \textbf{MMSI-Bench} & \textbf{MindCube} & \textbf{ViewSpatial} & \textbf{SITE} & \textbf{BLINK} & \textbf{3DSR} & \textbf{EmbSpatial} & \textbf{Avg.} \\
\midrule
\rowcolor{gray!15}
\multicolumn{10}{l}{\textit{\textbf{Proprietary Models}}} \\
Seed-1.6 & 49.90 & 38.30 & 48.80 & 43.90 & 54.60 & 65.90 & 56.90 & 75.40 & 54.20 \\
Gemini-2.5-Pro & 53.60 & 38.00 & 57.60 & 46.10 & 57.10 & 73.50 & 59.30 & 78.80 & 58.00 \\
Grok-4-2025 & 47.90 & 37.80 & 63.60 & 43.20 & 47.00 & 56.40 & 54.90 & 75.50 & 53.30 \\
GPT-5 & 55.00 & 41.80 & 56.30 & 45.60 & 61.90 & 68.00 & 60.30 & 81.60 & 58.80 \\
Gemini-3-Pro & 52.50 & 45.20 & 70.90 & 50.40 & 62.30 & 76.00 & 68.90 & 84.30 & 63.80 \\
\midrule
\rowcolor{gray!15}
\multicolumn{10}{l}{\textit{\textbf{Standalone MLLMs}}} \\
Qwen2.5-VL-7B~\cite{qwen2025qwen25technicalreport} & 32.30 & 26.80 & 36.00 & 36.90 & 37.00 & 55.90 & 47.50 & 71.80 & 43.10 \\
Qwen3-VL-8B~\cite{yang2025qwen3technicalreport} & \underline{57.90} & 31.10 & 29.40 & 42.20 & \textbf{45.70} & \textbf{66.70} & 53.90 & \textbf{77.70} & 50.60 \\
InternVL3-8B~\cite{chen2024internvlscalingvisionfoundation} & 42.10 & 28.00 & 41.50 & 38.70 & 41.00 & 53.50 & 44.30 & \underline{76.30} & 45.10 \\
\midrule
\rowcolor{gray!15}
\multicolumn{10}{l}{\textit{\textbf{3D-MLLMs}}} \\
VLM-3R~\cite{fan2026vlm3r} & \textbf{60.00} &28.10 &35.61 & 40.56 & 36.21 & 51.92 & 51.67 & 68.46 & 46.56 \\
Spatial-MLLM~\cite{wu2025spatialmllmboostingmllmcapabilities} & 48.40 & 25.40 & 33.65 & 34.27 & 25.64 & 40.92 & 45.17 & 49.36 & 37.85 \\
VG-LLM~\cite{zheng2025learning} & 50.00 & 29.00 & 34.7 & 41.5 & 35.8 & 54.20 & 50.80 & 72.30 & 45.18 \\
\midrule
\rowcolor{gray!15}
\multicolumn{10}{l}{\textit{\textbf{UMM Baselines}}} \\
BAGEL-7B-MoT~\cite{deng2025bagel}  & 31.40 & 31.00 & 34.70 & 41.30 & 36.58 & 63.54 & 50.20 & 73.10 & 45.22 \\
Omni-View-7B~\cite{hu2025omniview} & 55.40 & 29.20 & 35.57 & 48.02 & 32.00 & 58.65 & 50.84 & 67.11 & 47.09 \\
\midrule
\rowcolor{gray!15}
\multicolumn{10}{l}{\textit{\textbf{Ours}}} \\
\textit{V2R-Teacher-7B} & 36.29 & \underline{33.40} & \underline{52.96} & \underline{49.73} & 42.29 & 64.80 & \underline{55.86} & 73.41 & \underline{51.09} \\
\textit{V2R-Student-7B} & 38.46 & \textbf{34.90} & \textbf{54.61} & \textbf{49.92} & \underline{43.72} & \underline{64.91} & \textbf{56.84} & 73.95 & \textbf{52.16} \\
\bottomrule
\end{tabular}%
}
\vspace{-3mm}
\end{table*}

\paragraph{Benchmarks and Baselines.} We evaluate V2R on 3D spatial reasoning on the EASI8~\cite{cai2025holisticevaluationmultimodalllms} benchmark which provides a formal method for assessing a UMM's spatial reseaoning capibility across single view and multi-view setups. It tests perspective taking, cross view correspondence, relative distance estimation and mental rotation across various environments. We also test V2R on 3D scene understanding by evaluating it on ScanQA~\cite{azuma2022scanqa} and SQA3D~\cite{ma2022sqa3d}. Finally, we evaluate the generative fidelity of \textit{V2R-Teacher} by measuring the quality of its synthesized novel views on 300 randomly selected scenes from the Re10K test set following ~\cite{chen2025flexworld}.

\begin{table}[!t]
\centering
\caption{\textbf{Quantitative comparison on 3D QA benchmarks.}}
\vspace{-3mm}
\label{tab:3d_qa_grounding}
\footnotesize
\setlength{\tabcolsep}{4pt}
\resizebox{\columnwidth}{!}{%
\begin{tabular}{l | c c | c c c c}
\toprule
\textbf{Method} & \multicolumn{2}{c|}{\textbf{SQA3D}} & \multicolumn{4}{c}{\textbf{ScanQA}} \\
\cmidrule(lr){2-3} \cmidrule(lr){4-7}
 & \textbf{EM} & \textbf{EM-R} & \textbf{CIDEr} & \textbf{BLEU-4} & \textbf{METEOR} & \textbf{ROUGE} \\
\midrule
\rowcolor{gray!15}
\multicolumn{7}{l}{\textit{\textbf{Standalone MLLMs}}} \\
InternVL2.5-8B~\cite{chen2025expandingperformanceboundariesopensource} & 33.0 & 45.3 & 62.5 & 3.3 & 14.5 & 34.3 \\
Qwen2-VL-7B~\cite{wang2024qwen2vlenhancingvisionlanguagemodels} & 48.5 & -- & 53.9 & 3.0 & 11.4 & 29.3 \\
LLaVA-Video-7B~\cite{zhang2025llavavideovideoinstructiontuning} & 48.5 & -- & 88.7 & 3.1 & 17.7 & 44.6 \\
SPAR-7B~\cite{zhang2026flatlandspaceteachingvisionlanguage} & 58.1 & -- & 90.7 & 15.3 & -- & -- \\
SpatialMLLM~\cite{wu2025spatialmllmboostingmllmcapabilities} & 55.9 & 58.7 & 91.8 & 14.8 & 18.4 & 45.0 \\
\midrule
\rowcolor{gray!15}
\multicolumn{7}{l}{\textit{\textbf{Unified Multimodal Models}}} \\
Omni-View-7B~\cite{hu2025omniview} & 59.2 & 61.9 & 103.0 & 16.2 & 20.1 & 49.0 \\
\textit{V2R-Student-7B} & \textbf{59.3} & \underline{61.9} & \underline{102.5} & \textbf{16.7} & \textbf{20.3} & \underline{48.9} \\
\bottomrule
\end{tabular}%
}
\vspace{-3mm}
\end{table}

\subsection{Experimental Results}
\label{subsec:main_results} 
\paragraph{Evaluation on 3D Spatial Intelligence.}
\cref{tab:easi8_main} summarizes our quantitative results across the EASI-8 benchmark suite. Existing standalone MLLMs, 3D-augmented MLLMs, and the standard BAGEL-7B-MoT base model struggle on tasks requiring multi-view mental modeling and cross-view correspondence, indicating that 2D pretraining or auxiliary 3D encoders alone do not suffice for consistent 3D geometric reasoning. In contrast, our \textit{V2R-Teacher} substantially boosts spatial reasoning over the base model, outperforming both strong standalone MLLMs and 3D-MLLMs while delivering pronounced gains on MindCube and ViewSpatial. Remarkably, our \textit{V2R-Student} trained with \textit{Look-Around Distillation} further elevates overall performance, surpassing both the base model and its own \textit{V2R-Teacher} with notable improvements on VSI-Bench, MindCube, MMSI-Bench, and SITE. Crucially, it achieves these gains while discarding the generation pathway and requiring no camera poses or external 3D encoders at inference.

\begin{table}[!t]
\centering
\caption{\textbf{Quantitative comparison on Novel View Synthesis.}}
\vspace{-3mm}
\label{tab:nvs_scene_gen}
\footnotesize
\setlength{\tabcolsep}{8pt}
\resizebox{0.85\columnwidth}{!}{%
\begin{tabular}{l | c c c}
\toprule
\textbf{Methods} & \textbf{PSNR}~$\uparrow$ & \textbf{SSIM}~$\uparrow$ & \textbf{LPIPS}~$\downarrow$ \\
\midrule
\rowcolor{gray!15}
\multicolumn{4}{l}{\textit{\textbf{Task-Specific Models}}} \\
LucidDreamer~\cite{liang2023luciddreamerhighfidelitytextto3dgeneration} & 22.86 & 0.782 & 0.194 \\
MotionCtrl~\cite{wang2024motionctrl} & 16.21 & 0.581 & 0.381 \\
See3D~\cite{ma2025itgotitlearning} & 22.91 & 0.790 & 0.182 \\
ViewCrafter~\cite{yu2024viewcrafter} & 22.92 & 0.788 & 0.183 \\
FlexWorld-5B~\cite{chen2025flexworld} & 23.21 & 0.791 & 0.178 \\
Voyager-13B~\cite{huang2025voyager} & 23.12 & 0.793 & 0.175 \\
\midrule
\rowcolor{gray!15}
\multicolumn{4}{l}{\textit{\textbf{Unified Multimodal Models}}} \\
Omni-View-7B~\cite{hu2025omniview} & 23.89 & 0.818 & \textbf{0.113} \\
\textit{V2R-Teacher-7B} & \textbf{24.24} & \textbf{0.824} & \underline{0.118} \\
\bottomrule
\end{tabular}%
}
\vspace{-3mm}
\end{table}

\paragraph{Evaluation on 3D VQA.} ~\cref{tab:3d_qa_grounding} reports 3D question answering performance on SQA3D and ScanQA. Operating strictly from 2D multi-view observations without any 3D point clouds or depth inputs, \textit{V2R-Student} consistently outperforms all the standalone MLLMs and closely matches the performance of UMMs across both benchmarks. Notably, our \textit{V2R-Student} is competitive with Omni-View-7B despite training on a compact 100K sample budget, demonstrating that the geometric priors transferred via \textit{Look-Around Distillation} generalize and are effective for 3D scene understanding.

\begin{table*}[!t]
\centering
\caption{\textbf{Ablation studies of framework components, Stage 1 loss objectives, and Stage 2 distillation strategies on the EASI-8.}}
\vspace{-3mm}
\label{tab:combined_ablations}
\setlength{\tabcolsep}{2.8pt}
\renewcommand{\arraystretch}{1.08}
\resizebox{0.95\textwidth}{!}{%
\begin{tabular}{l | ccc | cccccccc | c}
\toprule
\textbf{Method / Variant} & \multicolumn{3}{c|}{\textbf{Configuration}} & \textbf{VSI-Bench} & \textbf{MMSI-Bench} & \textbf{MindCube} & \textbf{ViewSpatial} & \textbf{SITE} & \textbf{BLINK} & \textbf{3DSR} & \textbf{EmbSpatial} & \textbf{Avg.} \\
\midrule

\rowcolor{gray!15}
\textit{\textbf{(a) Framework Components}} & $\boldsymbol{\mathcal{L}_{\text{VQA}}}$ & $\boldsymbol{\mathcal{L}_{\text{NVS}}}$ & $\boldsymbol{\mathcal{L}_{\text{LASD}}}$ & & & & & & & & & \\
BAGEL-7B-MoT~\cite{deng2025bagel} & $\times$ & $\times$ & $\times$ & 31.40 & 31.00 & 34.70 & 41.30 & 36.58 & 63.54 & 50.20 & 73.10 & 45.22 \\
BAGEL-7B-FT & $\checkmark$ & $\times$ & $\times$ & 33.08 & 33.20 & 46.60 & 42.65 & 39.18 & 63.89 & 42.11 & 69.20 & 46.24 \\
V2R-Teacher-7B & $\checkmark$ & $\checkmark$ & $\times$ & 36.29 & 33.40 & 52.96 & 49.73 & 42.29 & 64.80 & 55.86 & 73.41 & 51.09 \\
V2R-Student-7B & $\checkmark$ & $\checkmark$ & $\checkmark$ & \textbf{38.46} & \textbf{34.90} & \textbf{54.61} & \textbf{49.92} & \textbf{43.72} & \textbf{64.91} & \textbf{56.84} & \textbf{73.95} & \textbf{52.16} \\
\midrule

\rowcolor{gray!15}
\textit{\textbf{(b) Stage 1 Loss Ablation}} & $\boldsymbol{\mathcal{L}_{\text{VQA}}}$ & $\boldsymbol{\mathcal{L}_{\text{NVS}}}$ & $\boldsymbol{\mathcal{L}_{\text{LASD}}}$ & & & & & & & & & \\
V2R-Teacher-7B & $\times$ & $\checkmark$ & $\times$ & 31.85 & 30.10 & 38.40 & 42.15 & 36.10 & 61.40 & 49.10 & 69.70 & 44.85 \\
V2R-Teacher-7B & $\checkmark$ & $\times$ & $\times$ & 33.08 & 33.20 & 46.60 & 42.65 & 39.18 & 63.89 & 42.11 & 69.20 & 46.24 \\
V2R-Teacher-7B & $\checkmark$ & $\checkmark$ & $\times$ & \textbf{36.29} & \textbf{33.40} & \textbf{52.96} & \textbf{49.73} & \textbf{42.29} & \textbf{64.80} & \textbf{55.86} & \textbf{73.41} & \textbf{51.09} \\
\midrule

\rowcolor{gray!15}
\textit{\textbf{(c) Stage 2 Distillation}} & $\boldsymbol{\mathcal{L}_{\text{VQA}}}$ & $\boldsymbol{\mathcal{L}_{\text{Vanilla}}}$ & $\boldsymbol{\mathcal{L}_{\text{LASD}}}$ & & & & & & & & & \\
V2R-Student-7B & $\checkmark$ & $\checkmark$ & $\times$ & 36.45 & 33.52 & 52.14 & 49.18 & 41.85 & 64.62 & 55.38 & 73.58 & 50.84 \\
V2R-Student-7B & $\checkmark$ & $\times$ & $\checkmark$ & \textbf{38.46} & \textbf{34.90} & \textbf{54.61} & \textbf{49.92} & \textbf{43.72} & \textbf{64.91} & \textbf{56.84} & \textbf{73.95} & \textbf{52.16} \\
\bottomrule
\end{tabular}%
}
\vspace{-2mm}
\end{table*}

\begin{table*}[!t]
\centering
\caption{\textbf{Ablation of Pl\"ucker ray embeddings and Dual-pathway Source Conditioning for V2R-Teacher-7B on the EASI-8.}}
\vspace{-3mm}
\label{tab:arch_ablations}
\setlength{\tabcolsep}{3.4pt}
\renewcommand{\arraystretch}{1.08}
\resizebox{0.95\textwidth}{!}{%
\begin{tabular}{l | cc | cccccccc | c}
\toprule
\textbf{Method / Variant} & \multicolumn{2}{c|}{\textbf{Configuration}} & \textbf{VSI-Bench} & \textbf{MMSI-Bench} & \textbf{MindCube} & \textbf{ViewSpatial} & \textbf{SITE} & \textbf{BLINK} & \textbf{3DSR} & \textbf{EmbSpatial} & \textbf{Avg.} \\
\midrule

\rowcolor{gray!15}
\textit{\textbf{(a) Pl\"ucker Ray Embeddings}} & \textbf{Pl\"ucker} & \textbf{Dual Cond.} & & & & & & & & & \\
V2R-Teacher-7B & $\times$ & $\checkmark$ & 33.40 & 32.80 & 47.10 & 43.50 & 40.12 & 64.10 & 44.50 & 70.80 & 47.04 \\
V2R-Teacher-7B & $\checkmark$ & $\checkmark$ & \textbf{36.29} & \textbf{33.40} & \textbf{52.96} & \textbf{49.73} & \textbf{42.29} & \textbf{64.80} & \textbf{55.86} & \textbf{73.41} & \textbf{51.09} \\
\midrule

\rowcolor{gray!15}
\textit{\textbf{(b) Dual Source Conditioning}} & \textbf{Pl\"ucker} & \textbf{Dual Cond.} & & & & & & & & & \\
V2R-Teacher-7B & $\checkmark$ & $\times$ & 34.59 & 31.30 & 48.62 & 45.43 & 37.74 & \textbf{64.90} & 51.56 & 72.58 & 48.34 \\
V2R-Teacher-7B & $\checkmark$ & $\checkmark$ & \textbf{36.29} & \textbf{33.40} & \textbf{52.96} & \textbf{49.73} & \textbf{42.29} & 64.80 & \textbf{55.86} & \textbf{73.41} & \textbf{51.09} \\
\bottomrule
\end{tabular}%
}
\vspace{-2mm}
\end{table*}

\paragraph{Evaluation on NVS.}\cref{tab:nvs_scene_gen} evaluates the generative fidelity of our \textit{V2R-Teacher} on the Re10K benchmark. A core requirement of \textit{Look-Around Distillation} is that the teacher can synthesize geometrically and photometrically faithful intermediate views on $\mathcal{D}_{\text{distill}}$ to expand the visual context of the student. For evaluation, we uniformly sample 4 frames in a 25 frame window which we use as input and render the remaining 21 frames.  Our \textit{V2R-Teacher} outperforms previous specialized task-specific camera-conditioned diffusion models as well as the UMM. Our results demonstrate that routing the source views through both the  understanding branch and the generation branch of the UMM enables the transformer to jointly preserve global 3D scene structure and fine-grained visual detail.

\begin{figure*}[t]
    \centering
    \includegraphics[width=0.99\textwidth]{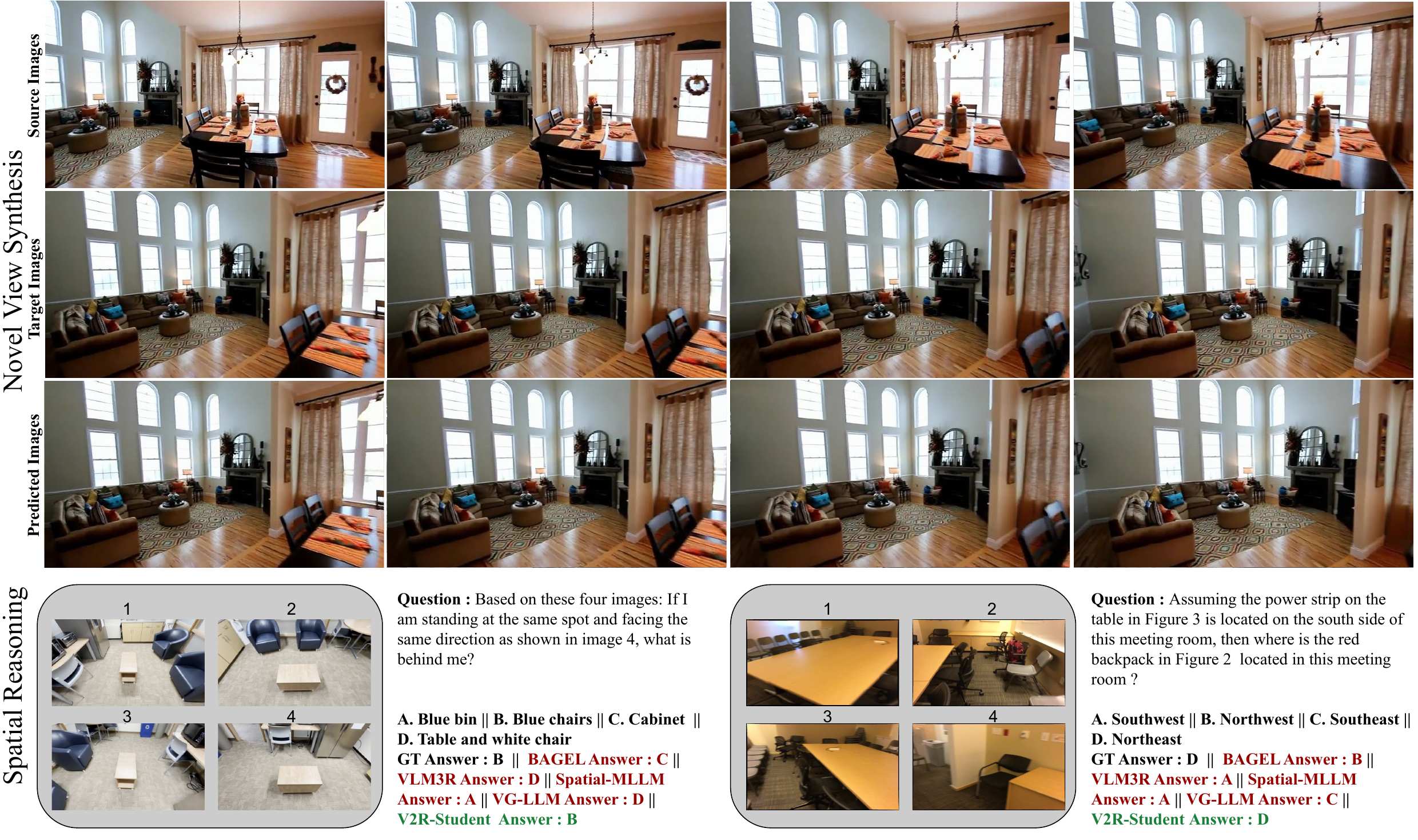}
    \vspace{-3mm}
    \caption{\textbf{Qualitative Results}: \textit{V2R-Teacher} generates high-fidelity, view-consistent novel views on RealEstate10K (Top), while \textit{V2R-Student} excels at multi-view spatial reasoning (Bottom).}
    \label{fig:nvs_vqa_qualitative}
    \vspace{-1mm}
\end{figure*}

\subsection{Ablation Study and Diagnostic Analysis}
\label{sec:ablations}

\paragraph{Framework Components.} \cref{tab:combined_ablations} (a) evaluates each stage against the base BAGEL-7B-MoT. Standard supervised fine-tuning ($\mathcal{L}_{\text{VQA}}$) yields marginal gains, as text-only supervision lacks explicit geometric grounding for multi-view reasoning. Conversely, our NVS objective ($\mathcal{L}_{\text{VQA}}$+$\mathcal{L}_{\text{NVS}}$) in \textit{V2R-Teacher-7B} substantially boosts performance, especially on 3D-intensive tasks like mental rotation and spatial reasoning. Finally, applying \textit{Look-Around Distillation} ($\mathcal{L}_{\text{LASD}}$) in \textit{V2R-Student-7B} further elevates performance across all benchmarks, validating our two-stage paradigm for building 3D geometry-aware student models.

\paragraph{Stage 1 Loss Objectives.} \cref{tab:combined_ablations} (b) isolates the impact of $\mathcal{L}_{\text{NVS}}$ and $\mathcal{L}_{\text{VQA}}$ on \textit{V2R-Teacher-7B}. Optimizing only $\mathcal{L}_{\text{NVS}}$ improves 3D-intensive tasks like mental rotation but degrades VQA accuracy, as the language head lacks formatting supervision. In comparison, optimizing $\mathcal{L}_{\text{VQA}}$ alone adapts the model to spatial QA formatting but yields only marginal gains as text-only supervision fails to induce a coherent 3D scene representation. Jointly optimizing both objectives ($\mathcal{L}_{\text{VQA}} + \mathcal{L}_{\text{NVS}}$) provides a jump across all benchmarks, verifying that $\mathcal{L}_{\text{NVS}}$ injects implicit 3D geometry into the shared transformer while $\mathcal{L}_{\text{VQA}}$ binds these geometric representations to the spatial reasoning task.
\paragraph{Stage 2 Distillation Strategy.}
\cref{tab:combined_ablations} (c) compares our proposed \textit{Look-Around Distillation} ($\mathcal{L}_{\text{LASD}}$) against standard vanilla logit distillation ($\boldsymbol{\mathcal{L}_{\text{Vanilla}}}$) from the Stage 1 teacher. When distilling on the exact same unaugmented input views, vanilla distillation transfers the teacher's soft knowledge but its overall performance tracks slightly below the teacher's baseline, as it fails to expose the student to the teacher's intermediate multi-view synthesized images. By contrast, $\mathcal{L}_{\text{LASD}}$ causes \textit{V2R-Student-7B} to align its latent representations with the teacher's privileged multi-view 3D geometry knowledge and expands the student's visual input by providing explicit synthesized novel viewpoints. This look-around conditioning allows the student to outperform both vanilla distillation and the teacher, yielding gains on tasks like mental rotation and spatial reasoning without requiring camera poses at inference time.

\paragraph{Pl\"ucker Ray Embeddings.} \cref{tab:arch_ablations} (a) examines the necessity of the Pl\"ucker ray embeddings for conditioning the \textit{V2R-Teacher-7B}. Removing Pl\"ucker ray embeddings leaves the model without ray origin and direction which causes the overall performance to drop sharply and only marginally better than standard text-only fine-tuning. Without an explicit 3D coordinate frame, the shared transformer cannot accurately triangulate scene geometry during NVS, resulting in severe degradation on tasks requiring absolute spatial positioning and perspective transformations. In contrast, 2D-centric semantic tasks remain relatively unaffected. This confirms that the NVS flow-matching objective relies on explicit camera ray coordinates to effectively induce 3D spatial reasoning.

\vspace{-2.5mm}
\paragraph{Dual-pathway Source Conditioning}
Finally, \cref{tab:arch_ablations} (b) evaluates conditioning the source views through the generation branch alone versus our dual path approach. Routing source views exclusively through the generation branch improves 3D transformation tasks because its latents retain pixel-level geometry, but overall accuracy drops. Omitting the understanding pathway causes notable drops on semantic spatial benchmarks since generation latents lack high-level semantics. Encoding source views through both pathways ensures object semantics and 3D geometry are jointly preserved across cross-view attention layers.

\vspace{-3.5mm}
\paragraph{Qualitative Results.}
\cref{fig:nvs_vqa_qualitative} presents qualitative results on both generative NVS of \textit{V2R-Teacher} and multi-view spatial reasoning capability of \textit{V2R-Student}. Routing the source views through both the understanding and generation branches enables \textit{V2R-Teacher} to maintain coherent 3D perspective geometry and textures across viewpoint transitions, ensuring reliable look-around views for Stage 2 distillation. Furthermore, the VQA examples illustrate that \textit{V2R-Student} excels at cross-view spatial reasoning directly from multi-view images, unlike the  existing 3D-MLLM baselines.

\section{Conclusion}
We presented \textit{View-to-Reason (V2R)}, a two-stage training and distillation framework that unlocks 3D spatial reasoning in UMMs without requiring camera poses, external 3D encoders, or generative overhead at inference time. In \textit{Stage 1}, our \textit{V2R-Teacher} jointly optimizes spatial VQA and flow-matching novel view synthesis, routing source views through both the understanding and generation branches to internalize view-consistent 3D scene geometry within the shared transformer backbone. In \textit{Stage 2}, \textit{Look-Around Distillation} transfers the teacher's geometric representations into the \textit{V2R-Student} by augmenting the student's visual context with synthesized intermediate views. Extensive evaluations across spatial reasoning and 3D scene understanding benchmarks  demonstrate that our student substantially outperforms standard fine-tuning and even surpasses its own teacher, establishing NVS is a powerful pretext task for creating spatially intelligent for multimodal models. 

\clearpage
\newpage

{
    \small
    \bibliographystyle{ieeenat_fullname}
    \bibliography{main}
}

\clearpage
\setcounter{page}{1}
\maketitlesupplementary
\appendix 

\let\addcontentsline\oldaddcontentsline
\begingroup
\let\clearpage\relax
\setcounter{tocdepth}{2} 
\tableofcontents
\endgroup
\vspace{1mm}
\hrule
\vspace{3mm}

\section{Dataset Curation for Distillation}
\label{sec:dataset_curation}

To transfer the teacher's pose-privileged geometric reasoning to the student, we curate the 40K-sample distillation dataset $\mathcal{D}_{\text{distill}}$ directly from the posed multi-view trajectories in $\mathcal{D}_{\text{NVS}}$. Since $\mathcal{D}_{\text{NVS}}$ provides calibrated camera trajectories but lacks spatial reasoning annotations, constructing $\mathcal{D}_{\text{distill}}$ involves sampling $N$ posed source views $(I_{\text{src}}, C_{\text{src}})$ from each trajectory and pairing them with spatial reasoning queries $x$ grounded in the underlying 3D scene layout. The dataset contains spatial reasoning tasks across six core types. ~\cref{tab:lasd_distribution} presents the task breakdown, sample counts, and dataset percentages. Below, we explain each task type in detail and our query generation pipeline.
\begin{table}[htbp]
\centering
\small
\begin{tabular}{lrr}
\toprule
\textbf{Task Type} & \textbf{Count} & \textbf{Percentage (\%)} \\
\midrule
Compass Heading       & 22,337 & 55.84\% \\
Camera Translation    &  7,338 & 18.35\% \\
Mental Rotation       &  7,250 & 18.12\% \\
Viewpoint Matching    &  1,339 &  3.35\% \\
Temporal Ordering     &  1,175 &  2.94\% \\
Route Planning        &    561 &  1.40\% \\
\midrule
\textbf{Total}        & \textbf{40,000} & \textbf{100.00\%} \\
\bottomrule
\end{tabular}

\caption{Task distribution and sample statistics for the 40K distillation dataset.}
\vspace{-5mm}
\label{tab:lasd_distribution}
\end{table}

\paragraph{Geometric Notation and Camera Poses}
For each video frame $i$, the camera pose is defined in the OpenCV coordinate convention by a world-to-camera extrinsic matrix $[R_i \mid \mathbf{t}_i] \in \mathrm{SE}(3)$, mapping world coordinates $\mathbf{x}_{\text{world}}$ to the camera optical frame $\mathbf{x}_{\text{cam}, i} = R_i \mathbf{x}_{\text{world}} + \mathbf{t}_i$. The camera center $\mathbf{C}_i \in \mathbb{R}^3$ in world coordinates and the optical axis unit vector $\mathbf{v}_{\text{fwd}, i} \in \mathbb{R}^3$ are given by:
\begin{equation}
\mathbf{C}_i = -R_i^T \mathbf{t}_i, \qquad \mathbf{v}_{\text{fwd}, i} = R_i^T \begin{bmatrix} 0 \\ 0 \\ 1 \end{bmatrix}
\end{equation}
Relative transformations between an initial frame $i$ and a subsequent frame $j$ are computed by reprojecting coordinates into the initial camera body frame:
\begin{equation}
\Delta \mathbf{t}_{\text{cam}_i} = R_i (\mathbf{C}_j - \mathbf{C}_i), \qquad \mathbf{f}_{j \to i} = (R_i R_j^T) \begin{bmatrix} 0 \\ 0 \\ 1 \end{bmatrix}
\end{equation}

\subsection{Compass Heading}
This task assesses the model's global orientation estimation, and direction mapping. The model must fix an arbitrary reference direction in the initial image (defining ``North'') and compute the observer's absolute cardinal or intercardinal orientation in the destination image across visual changes in viewpoint.

\paragraph{Sample \& Ground-Truth Generation.}
Given the first frame $i$ and last frame $j$ of a sampled trajectory, we transform frame $j$'s forward optical axis into camera $i$'s coordinate frame:
\begin{equation}
\mathbf{f}_{j \to i} = (R_i R_j^T) \begin{bmatrix} 0 \\ 0 \\ 1 \end{bmatrix} = \begin{bmatrix} f_x \\ f_y \\ f_z \end{bmatrix}.
\end{equation}
Projecting $\mathbf{f}_{j \to i}$ onto camera $i$'s horizontal $xz$-plane yields the relative clockwise yaw $\theta_{\text{cw}} = \mathrm{deg}(\mathrm{arctan2}(f_x, f_z)) \bmod 360^\circ$, which we quantize into 8 uniform cardinal and intercardinal sectors from North to North-West. In addition to the correct direction, three random choices are sampled from the remaining seven directions.

\begin{promptbox}[Compass Heading Prompt]

These images are captured sequentially along a camera trajectory in the same scene, starting from the first image to the last image. Assuming the observer in the first image is facing North, which cardinal direction is the observer facing in last image? \\[3pt]
\textbf{Options:} \\
A. North-East \quad B. South \quad C. West \quad D. North-West \\[3pt]
\textit{Answer with the option's letter from the given choices.}
\end{promptbox}

\subsection{Camera Translation}
This task measures visual odometry, 3D translation vector estimation, and camera motion. The model must isolate linear camera displacement from rotational motion and resolve motion into different coordinate axes.
\paragraph{Sample \& Ground-Truth Generation.}
The 3D translation displacement vector between the starting viewpoint $\mathbf{C}_i$ and the final viewpoint $\mathbf{C}_j$ is expressed in the frame of reference of the starting camera:
\begin{equation}
\Delta \mathbf{t}_{\text{cam}_i} = R_i (\mathbf{C}_j - \mathbf{C}_i) = \begin{bmatrix} \Delta x \\ \Delta y \\ \Delta z \end{bmatrix}
\end{equation}
The motion along the optical axis is categorized as forward ($\Delta z \ge 0$) or backward ($\Delta z < 0$), while the horizontal motion orthogonal to the line of sight is categorized as right ($\Delta x \ge 0$) or left ($\Delta x < 0$). The ground-truth option combines both axes:
\begin{equation}
\begin{aligned}
\text{Label}_{\text{GT}} = \text{``Moved } &[\text{forward} \mid \text{backward}] \\
&\text{and shifted } [\text{to the right} \mid \text{to the left}]\text{''}
\end{aligned}
\end{equation}
The other options  exhaustively cover the remaining possible directions.
\begin{promptbox}[Camera Translation Prompt]
These images are captured along a camera trajectory in the same scene, from the initial viewpoint to the final viewpoint.
In moving from first image to the last image, how did the camera move in 3D space? \\
\textbf{Options:} \\
A. Moved forward and shifted to the right \\
B. Moved backward and shifted to the right \\
C. Moved forward and shifted to the left \\
D. Moved backward and shifted to the left \\
\textit{Answer with the option's letter from the given choices directly.}
\end{promptbox}

\subsection{Mental Rotation}
Mental rotation evaluates the model's internal 3D angular rotational modeling capability. The model must determine the relative angular displacement and yaw rotation direction required to align the initial viewpoint with the final viewpoint, while being robust against camera drift.

\paragraph{Sample \& Ground-Truth Generation.}
The relative rotation between initial camera frame $R_i$ and final camera frame $R_j$ is evaluated by reprojecting the optical forward axis into camera $i$'s coordinate system:
\begin{equation}
\mathbf{f}_{j \to i} = (R_i R_j^T) \begin{bmatrix} 0 \\ 0 \\ 1 \end{bmatrix} = \begin{bmatrix} f_x \\ f_y \\ f_z \end{bmatrix} \implies \Delta \psi = \mathrm{deg}\left(\mathrm{arctan2}(f_x, f_z)\right)
\end{equation}
The rotation direction is determined by $\mathrm{sgn}(\Delta \psi)$, where positive values denote a rightward turn and negative values denote a leftward turn. 
To ensure rotational visual cues dominate over translation parallax without metric bias, we constrain the possible candidate trajectories by:
$|\Delta \psi| \ge 4.0^\circ$. The $|\Delta \psi| \ge 4.0^\circ$ bound acts as a filter that discards any camera jitter. 
The continuous rotation magnitude $M = |\Delta \psi|$ is then partitioned into five contiguous tiers mapped to human-readable multiple-choice intervals:
\begin{equation}
\text{Angular Bin}(M) = 
\begin{cases}
\text{``}5^\circ\text{--}10^\circ\text{''}, & 4.0^\circ \le M < 10.0^\circ \\
\text{``}10^\circ\text{--}15^\circ\text{''}, & 10.0^\circ \le M < 15.0^\circ \\
\text{``}15^\circ\text{--}25^\circ\text{''}, & 15.0^\circ \le M < 25.0^\circ \\
\text{``}30^\circ\text{--}40^\circ\text{''}, & 25.0^\circ \le M < 40.0^\circ \\
\text{``}45^\circ\text{ or more''}, & M \ge 40.0^\circ
\end{cases}
\end{equation}

The ground-truth label consists of the angular interval and turn direction:
\begin{equation}
\begin{aligned}
\text{Label}_{\text{GT}} = \text{``Rotate approximately } &[\text{Angular Bin}] \\
&\text{to the } [\text{left} \mid \text{right}]\text{''}
\end{aligned}
\end{equation}
The other options are generated by pairing the correct angular range with the inverted turn direction, as well as using alternative angular intervals with both directions.
\begin{promptbox}[Mental Rotation Prompt]
These images are captured sequentially along a camera trajectory in the same scene, from the initial viewpoint to the final viewpoint.
From the observer's viewing direction in the initial image, what rotation is required to face the perspective in the final image? \\
\textbf{Options:} \\
A. Rotate approximately 15\textdegree--25\textdegree{} to the right \\
B. Rotate approximately 15\textdegree--25\textdegree{} to the left \\
C. Rotate approximately 5\textdegree--10\textdegree{} to the right \\
D. Rotate approximately 45\textdegree{} or more to the left \\
\textit{Answer with the option's letter from the given choices directly.}
\end{promptbox}

\subsection{Viewpoint Matching}
Viewpoint matching examines the model's spatial visualization and novel view matching. Given an anchor view and a motion or trajectory instruction, the model must simulate the resulting viewpoint and identify the exact matching destination scene perspective from four visually plausible candidate views.
\paragraph{Sample \& Ground-Truth Generation.}
Between anchor frame and the destination frame, the relative displacement $\Delta \mathbf{j}_{\text{cam}_i} = R_i (\mathbf{C}_j - \mathbf{C}_i) = [\Delta x, \Delta y, \Delta z]^T$ and relative yaw $\Delta \psi = \mathrm{deg}(\mathrm{arctan2}(f_x, f_z))$ are computed to generate an explicit natural language action instruction (e.g., ``\textit{move forward into the scene and rotate your view to the right}''). 
The candidate image pool comprises the ground-truth destination frame $j$ alongside three optional frames from the sampled scene trajectory. The four candidate images are randomly assigned to options $\{A, B, C, D\}$.
\begin{promptbox}[Viewpoint Matching Prompt]
You are given one anchor view image and four candidate view images labeled A, B, C, and D captured in the same scene. \\
If you move forward into the scene and rotate your view to the right from the anchor viewpoint, which candidate image correctly matches the perspective you would see? \\
\textbf{Options:} \\
A:\texttt{<image>} 
B:\texttt{<image>} C:\texttt{<image>} D:\texttt{<image>} \\
\textit{Answer with the option's letter from the given choices directly.}
\end{promptbox}

\subsection{Temporal Ordering}
Temporal ordering evaluates the model's capacity of spatial timeline reconstruction and motion detection. The model must analyze an unordered set of camera views and determine their true temporal sequence.
\paragraph{Sample \& Ground-Truth Generation.}
Four intermediate frames $\{F_1, F_2, F_3, F_4\}$ along a camera trajectory with monotonically increasing timestamps ($t_1 < t_2 < t_3 < t_4$) are randomly shuffled. The model is presented with the shuffled images labeled as Frame~1 through Frame~4. 
The unique ground-truth answer string is already available to us:
\begin{equation}
\begin{aligned}
\text{Sequence}_{\text{GT}} = \text{Frame}(1) &\to \text{Frame}(2) \\
&\to \text{Frame}(3) \to \text{Frame}(4)
\end{aligned}
\end{equation}
The other three options are constructed random permutations of the frame sequence to yield valid alternate orderings.
\begin{promptbox}[Temporal Ordering Prompt]
These four images labeled Frame 1, Frame 2, Frame 3, and Frame 4 were captured sequentially along a camera walkthrough in the same scene, but are displayed in shuffled order. \\
Which option correctly identifies their chronological order from earliest to latest? \\
\textbf{Options:} \\
A. Frame 3 $\to$ Frame 1 $\to$ Frame 4 $\to$ Frame 2 \\
B. Frame 1 $\to$ Frame 2 $\to$ Frame 3 $\to$ Frame 4 \\
C. Frame 4 $\to$ Frame 3 $\to$ Frame 1 $\to$ Frame 2 \\
D. Frame 2 $\to$ Frame 4 $\to$ Frame 1 $\to$ Frame 3 \\
\textit{Answer with the option's letter from the given choices directly.}
\end{promptbox}

\subsection{Route Planning}
Route planning evaluates the model's path reasoning and  decision-making. The model is given a multi-frame trajectory sequence and must deduce the intermediate navigational turn required at a checkpoint to reach a goal.
\paragraph{Sample \& Ground-Truth Generation.}
Each trajectory is split at a midway waypoint $m$ into two segments: $i \to m$ and $m \to j$. After verifying forward motion along the first segment ($\Delta z \ge 0.02$ in $\Delta \mathbf{t}_{i \to m} = R_i(\mathbf{C}_m - \mathbf{C}_i)$), we compute the relative yaw from $m$ to $j$ in frame $m$'s coordinate frame:
\begin{equation}
\mathbf{f}_{j \to m} = (R_m R_j^T) [0, 0, 1]^T, \quad \Delta \psi = \mathrm{deg}(\mathrm{arctan2}(f_x, f_z)).
\end{equation}
The ground-truth turn is labeled ``Turn Left'' if $\Delta \psi < 0$ and ``Turn Right'' if $\Delta \psi > 0$, with the opposite turn and ``Turn Back'' serving as the other options.
We follow VLM3R ~\cite{fan2026vlm3r} and use the same prompt format.
\begin{promptbox}[Route Planning Prompt]
These are frames of a video captured sequentially along an indoor camera trajectory.
You are a robot beginning at the initial viewpoint  facing forward. You want to navigate to the destination viewpoint. You will perform the following actions: \\
1. Go forward through the intermediate trajectory viewpoints to the midway checkpoint.\\
2. [please fill in] \\
3. Go forward to the destination viewpoint. You have reached the final destination. \\
\textbf{Options:} \\
A. Turn Right \quad B. Turn Left \quad C. Turn Back \\
\textit{Answer with the option's letter from the given choices directly.}
\end{promptbox}

\begin{table*}[t]
\centering
\small
\setlength{\tabcolsep}{4pt}
\begin{tabular}{lccccccccc}
\toprule
\textbf{Method} & \textbf{VSI-Bench} & \textbf{MMSI-Bench} & \textbf{MindCube} & \textbf{ViewSpatial} & \textbf{SITE} & \textbf{BLINK} & \textbf{3DSR} & \textbf{EmbSpatial} & \textbf{Avg.} \\
\midrule
\rowcolor{gray!15}
\multicolumn{10}{l}{\textit{\textbf{(a)3D-MLLMs}}} \\
VLM-3R~\cite{fan2026vlm3r} & \textbf{60.00} & 28.10 & \underline{35.61} & 40.56 & 36.21 & 51.92 & \underline{51.67} & 68.46 & 46.56 \\
Spatial-MLLM~\cite{wu2025spatialmllmboostingmllmcapabilities} & 48.40 & 25.40 & 33.65 & 34.27 & 25.64 & 40.92 & 45.17 & 49.36 & 37.85 \\
VG-LLM~\cite{zheng2025learning} & 50.00 & 29.00 & 34.70 & 41.50 & 35.80 & 54.20 & 50.80 & \underline{72.30} & 45.18 \\
\midrule
\rowcolor{gray!15}
\multicolumn{10}{l}{\textit{\textbf{(b)UMM Baselines}}} \\
BAGEL-7B-MoT~\cite{deng2025bagel} & 31.40 & \underline{31.00} & 34.70 & 41.30 & \underline{36.58} & \textbf{63.54} & 50.20 & \textbf{73.10} & 45.22 \\
Omni-View-7B~\cite{hu2025omniview} & \underline{55.40} & 29.20 & 35.57 & \textbf{48.02} & 32.00 & 58.65 & 50.84 & 67.11 & \underline{47.09} \\
\midrule
\rowcolor{gray!15}
\multicolumn{10}{l}{\textit{\textbf{(c)Ours - VLM3R Dataset}}} \\
\textit{V2R-Teacher-7B} & 52.57 & \textbf{32.90} & \textbf{39.62} & \underline{45.30} & \textbf{41.48} & \underline{61.71} & \textbf{52.49} & 69.69 & \textbf{49.47} \\
\midrule
\rowcolor{gray!15}
\multicolumn{10}{l}{\textit{\textbf{(d)Ours - Data Parity}}} \\
\textit{V2R-Teacher-7B} & 37.22 & 29.03 & 37.19 & 47.16 & 41.83 & 59.13 & 51.52 & 66.46 & 46.19 \\
\bottomrule
\end{tabular}
\caption{Comparison of 3D-MLLMs, UMM baselines, and V2R-Teacher-7B on EASI-8.}
\label{tab:teacher_comparison}
\end{table*}

\section{Generalization on ScanNet}
\label{sec:scanet_res}
To verify that \textit{V2R} generalizes beyond a single spatial QA dataset, ~\cref{tab:teacher_comparison}(c) summarizes our quantitative results across the EASI8 benchmark suite after replacing the SenseNova-SI dataset with the ScanNet based VLM-3R dataset. Existing 3D-MLLMs and UMM baselines struggle to maintain balanced performance across diverse spatial reasoning tasks, often excelling on specific video benchmarks while lagging on multi-view correspondence and mental modeling. In contrast, our V2R-Teacher substantially boosts overall spatial reasoning over the base BAGEL-7B-MoT model, outperforming all 3D-MLLMs as well as Omni-View-7B while delivering  good performance on MMSI-Bench, MindCube, SITE, and 3DSR. Notably, because EASI8 spans both dense 32 frame video benchmarks (VSI-Bench) and sparse view benchmarks (MindCube), supervising with VLM-3R's 32-frame ScanNet sequences directly boosts VSI-Bench performance while causing a relative drop on sparse-view tasks like MindCube. Crucially, it achieves these gains without requiring external 3D encoders at inference, confirming that our NVS-grounded geometric priors aid in 3D spatial    reasoning.

\section{Data Parity}
\label{sec:data_parity}
~\cref{tab:teacher_comparison}(d) evaluates V2R-Teacher-7B (Parity), a data-parity control trained on the combined SSI-100K dataset and the additional 40K VQA samples we constructed. Under this setting, \textit{V2R-Teacher-7B}  still outperforms the base BAGEL-7B-MoT model as well as Spatial-MLLM and VG-LLM on average, while maintaining strong performance on ViewSpatial, SITE, MindCube, and 3DSR. However, compared to the original V2R-Teacher and V2R-Teacher-7B (VLM3R Data), simply augmenting the teacher with these additional VQA samples degrades overall accuracy across EASI8. This confirms that merely finetuning the teacher with extra data is insufficient to yield further spatial reasoning gains.

\section{Training and Inference details}
\label{sec:training_inference}

For training the teacher and the student, we use the AdamW optimizer with $\beta_1 = 0.9, \beta_2 = 0.95$ with a peak learning rate of $1 \times 10^{-5}$, and a linear warm-up schedule for the beginning 5\% of iterations. We train the teacher and the student for 10,000 steps with a packed sequence length of 50k, using 4 RTXPRO6000 GPUs. For the teacher, we set $\lambda_{\text{VQA}}=0.5$ and $\lambda_{\text{NVS}}=0.5$. For the student we set $\lambda_{\text{VQA}}=0.3$ and $\lambda_{\text{LASD}}=0.7$.

\paragraph{3D spatial reasoning inference.} Our model takes approximately $\sim 1.1-1.5$ seconds on average for a multi-view or multi-image sample and takes $\sim 4.5$ seconds for a dense 32-frame video based sample using a single RTXPRO6000 GPU.

\paragraph{NVS inference.} We generate a single image at resolution $640 \times 352$ and it takes $\sim 3.5$ seconds on a single RTXPRO6000 GPU.

\section{Limitations}
\label{sec:limitations}

While \textit{View-to-Reason} improves 3D spatial reasoning without external 3D encoders at inference, a few limitations remain. First, the teacher's NVS supervision relies on posed, largely static scenes, limiting generalization to highly dynamic or non-rigid environments. Secondly, performance across dense video (VSI-Bench) and sparse-view (MindCube) benchmarks remains sensitive to the training data mixture, making it difficult to maximize both settings simultaneously.

\onecolumn
\raggedbottom
\section{Qualitative Samples}
\label{sec:quali_sample}

{{\centering
    \includegraphics[width=\textwidth]{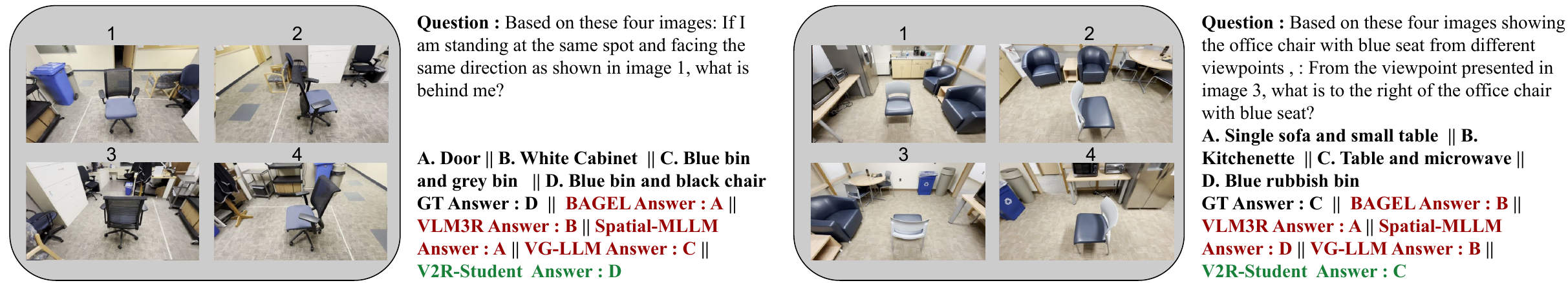}\par\vfill
    \includegraphics[width=\textwidth]{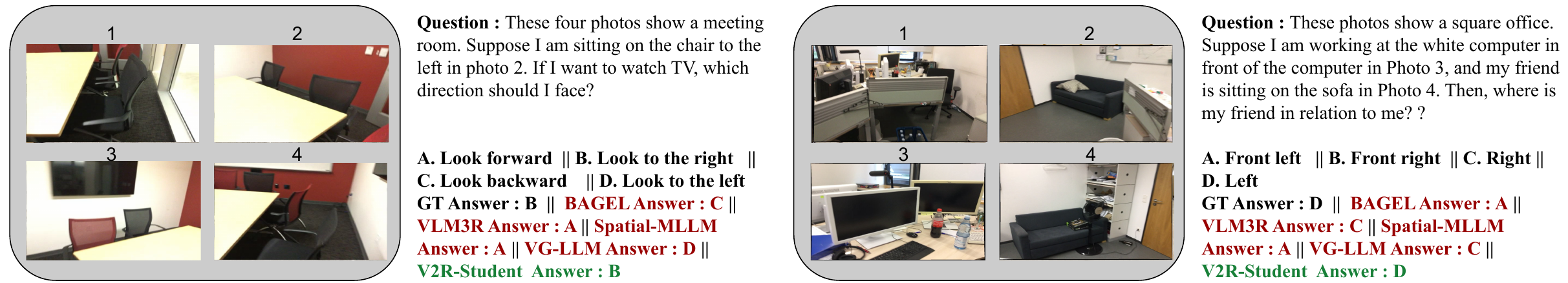}\par\vfill
    \includegraphics[width=\textwidth]{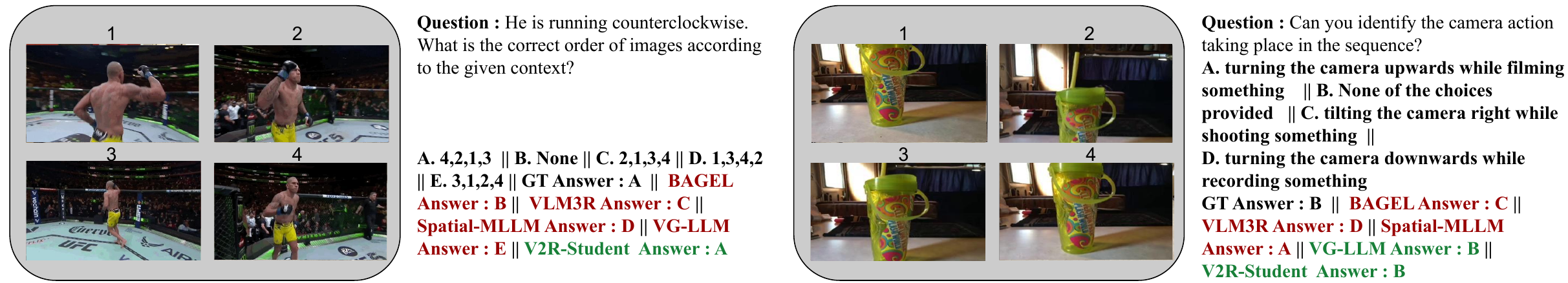}\par\vfill
    \includegraphics[width=\textwidth]{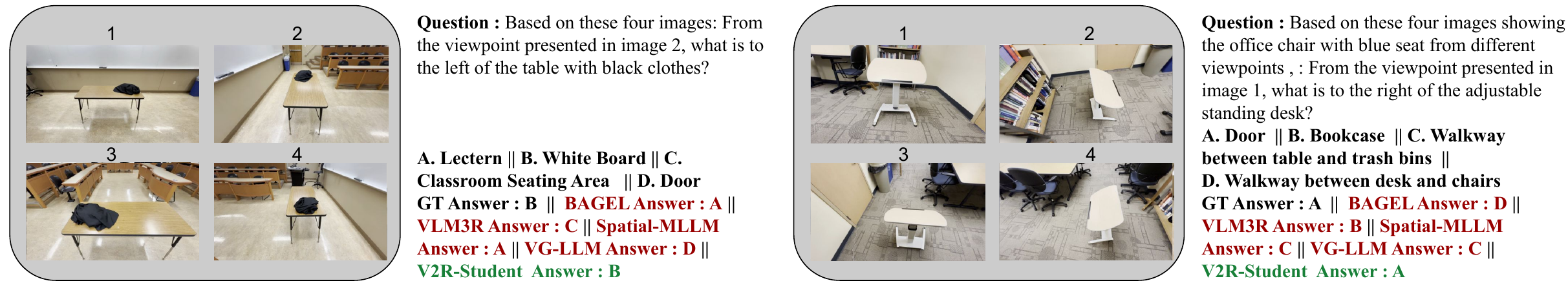}\par
    \captionof{figure}{Qualitative VQA samples.}
    \label{fig:vqa_supple_quali}
\par}}

\clearpage
{\centering
    \includegraphics[width=\textwidth, height=\textheight, keepaspectratio]{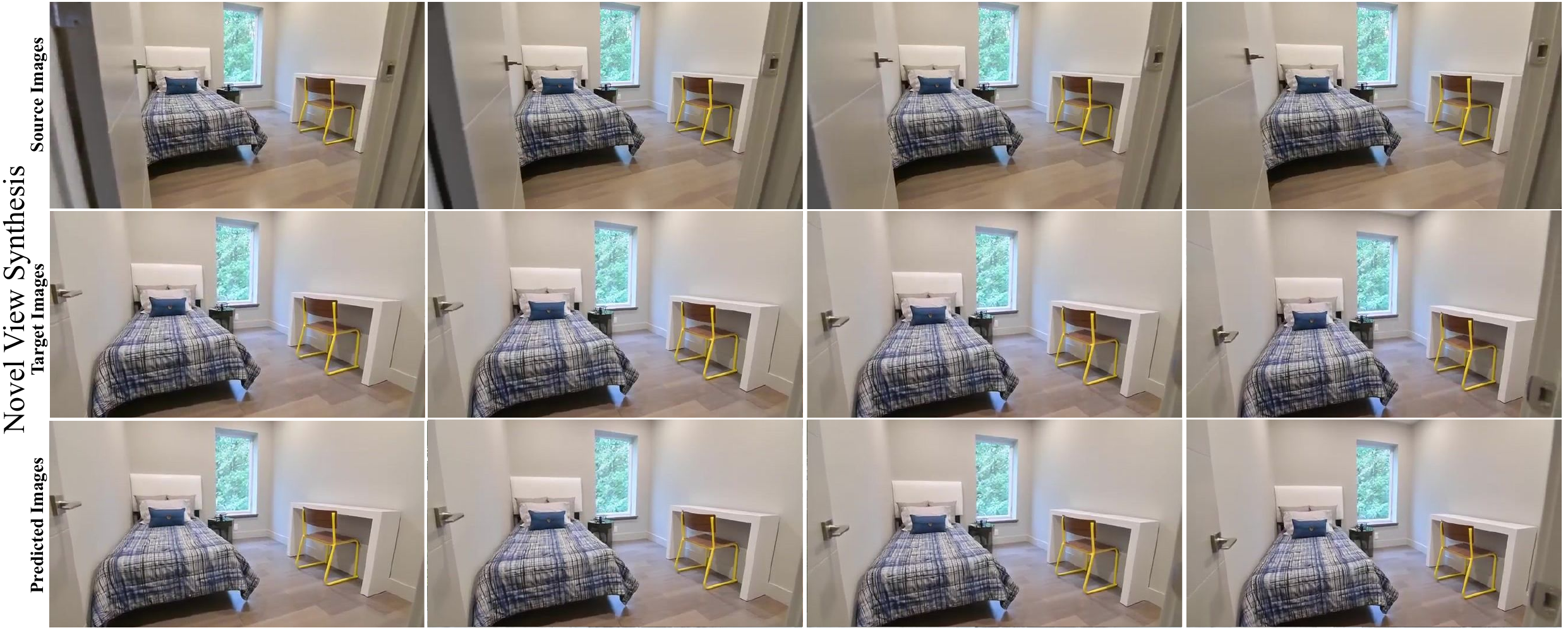}\par\vspace{0.5em}
    \includegraphics[width=\textwidth, height=\textheight, keepaspectratio]{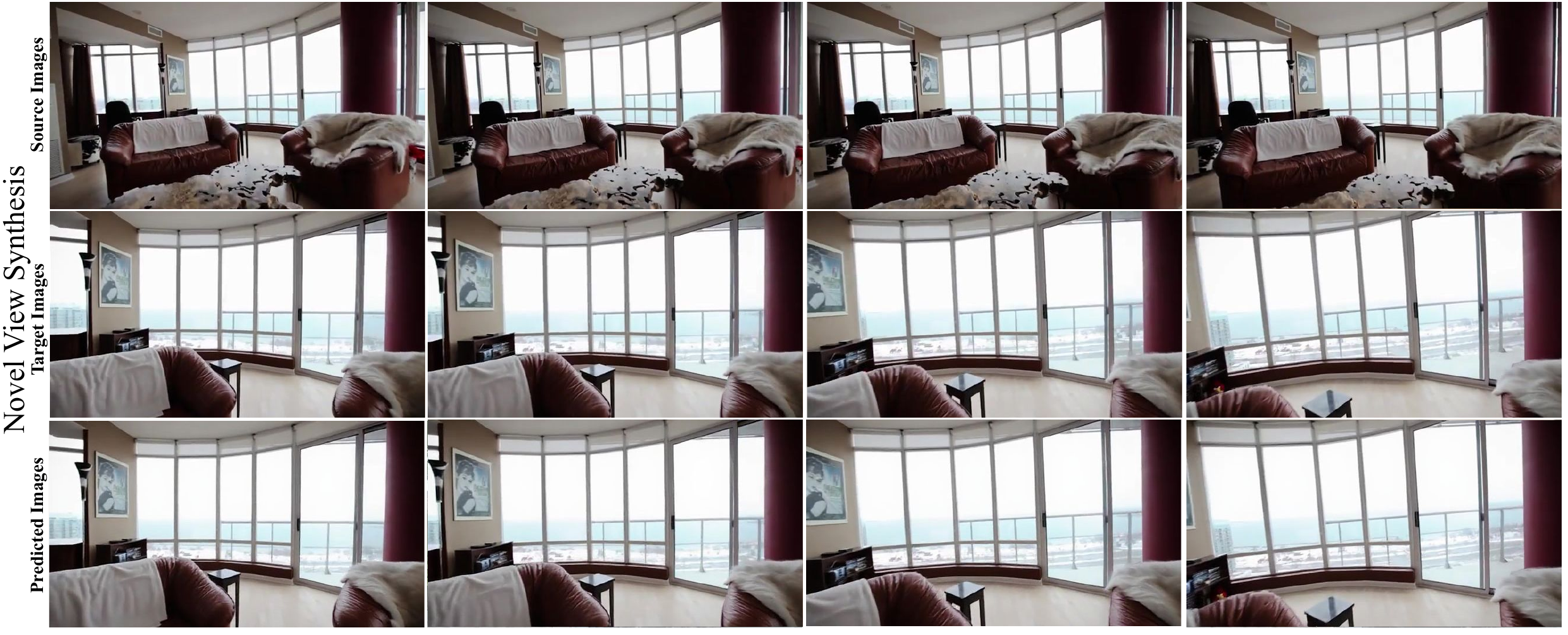}\par\vspace{0.5em}
    \includegraphics[width=\textwidth, height=\textheight, keepaspectratio]{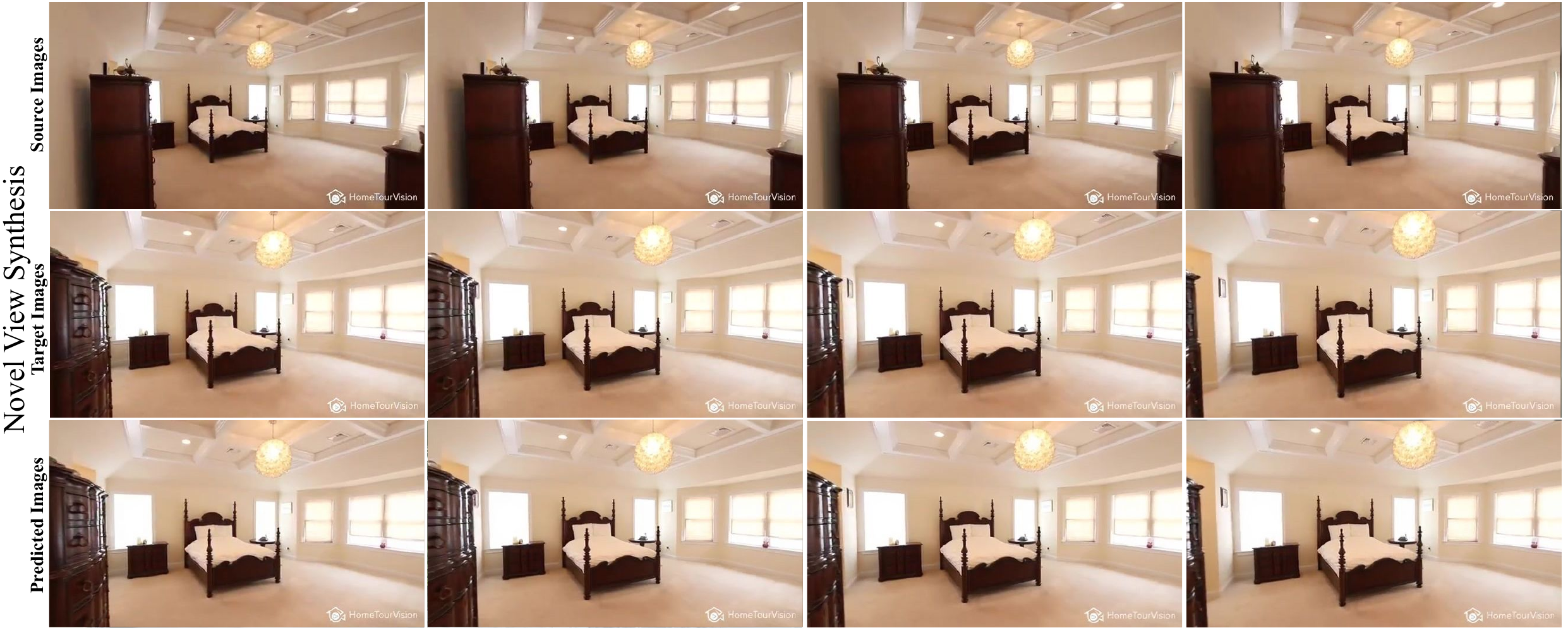}\par
    \captionof{figure}{Qualitative NVS results.}
    \label{fig:nvs_quali_bed_scene}
\par}

\end{document}